%% file: main.tex
\documentclass[letterpaper, 10 pt, conference]{ieeeconf}

\IEEEoverridecommandlockouts
\usepackage{amsmath,amsfonts,amssymb}
\usepackage{graphicx}
\usepackage{booktabs}
\usepackage[nocompress]{cite}
\usepackage{url}
\usepackage{flafter}
\usepackage{placeins}
\usepackage[table]{xcolor}
\makeatletter
\let\NAT@parse\undefined
\makeatother
\usepackage[hidelinks]{hyperref}
\hypersetup{
  pdftitle={DANCER: Learning Agile Visual Flight through Clutter},
  pdfauthor={Xin Guan, Yuanli Feng, Shengyang Wang, Xian Wang, Fanxing Li, Chengcheng Zhao, Jiming Chen, Shuo Li}
}

\makeatletter
\newcommand{\fullwidthfigurecaption}[1]{%
  \refstepcounter{figure}%
  \@makecaption{\fnum@figure}{#1}%
}
\makeatother

\newcommand{\demovideourl}{https://youtu.be/JRxS7zc3HPY}
\newcommand{\demovideolink}{\textcolor{black}{[\href{\demovideourl}{\textbf{\textit{video}}}]}}

\title{\LARGE \bf
DANCER: Learning Agile Visual Flight through Clutter
}

\input{metadata/authors}

\begin{document}

\maketitle
\thispagestyle{empty}
\pagestyle{empty}

\begin{abstract}
\input{sections/abstract}
\end{abstract}

\begin{figure}[t]
    \centering
    \includegraphics[width=\columnwidth]{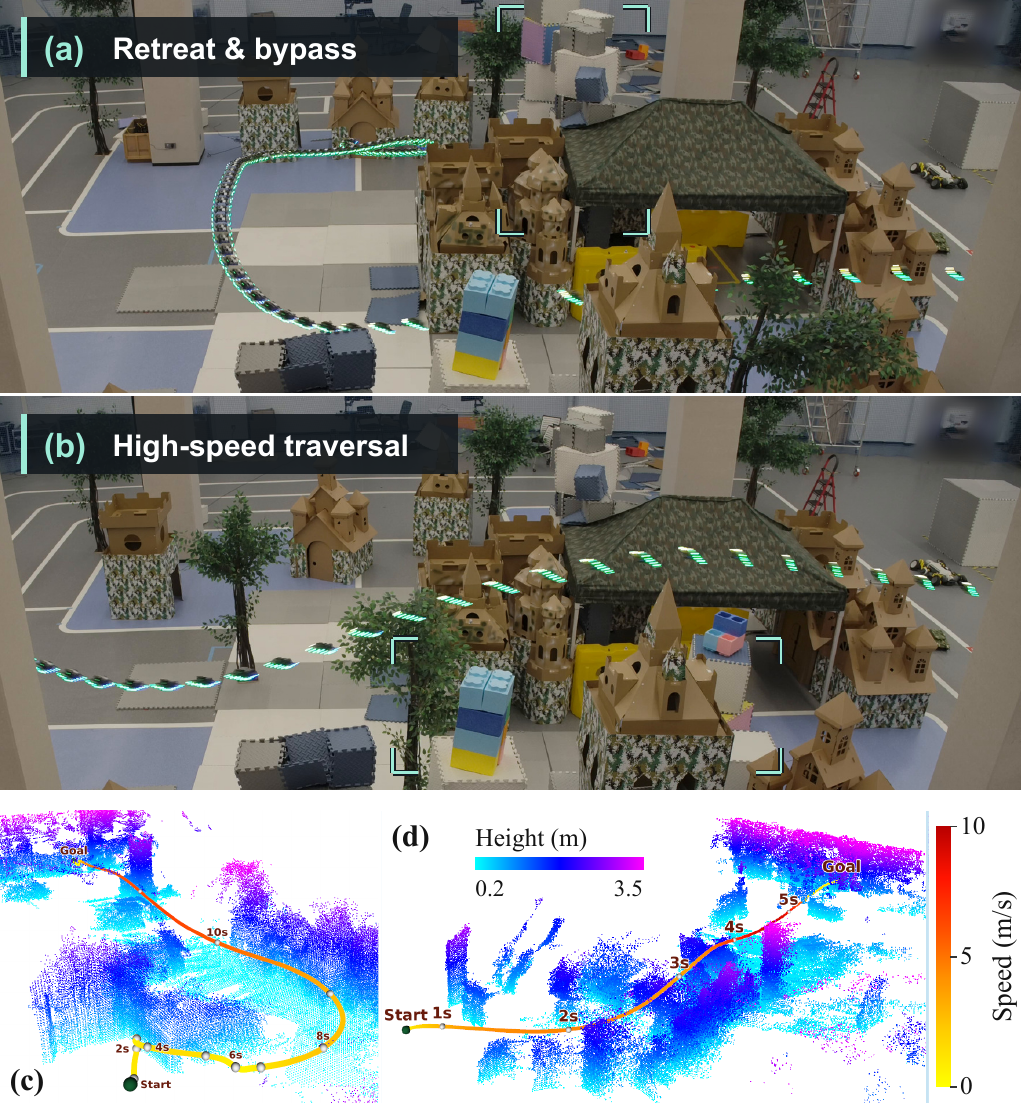}
    \caption{Real-world flight composite trajectories of DANCER through clutter. (a) Memory-assisted retreat and bypass when the forward path is fully blocked. (b) High-speed traversal with a climb over low obstacles, accelerating with up to $53^\circ$ pitch and reaching a peak speed of $9.4\,\mathrm{m/s}$. (c,d) Speed-colored trajectories over point clouds reconstructed from onboard depth images for the flights in (a,b), respectively.}
    \label{fig:first-page-overview}
\end{figure}

\input{sections/introduction}
\input{sections/method}
\input{sections/experiments}
\FloatBarrier
\input{sections/conclusion}

\input{references}

\end{document}

%% file: metadata/authors.tex
\author{Xin Guan$^{1,*}$, Yuanli Feng$^{1,*}$, Shengyang Wang$^{2}$, Xian Wang$^{1}$,\\
Fanxing Li$^{3}$, Chengcheng Zhao$^{1}$, Jiming Chen$^{1}$, Shuo Li$^{1}$%
\thanks{$^{*}$Equal contribution. Author order determined by dice rolling.}%
\thanks{$^{1}$The authors are with the College of Control Science and Engineering, Zhejiang University, Hangzhou 310027, China.
{\tt\small shuo.li@zju.edu.cn}}%
\thanks{$^{2}$The author is with the Department of Mechanical Engineering, Northwestern University, Evanston, IL 60208 USA.}%
\thanks{$^{3}$The author is with Shanghai Jiao Tong University, Shanghai, China.}%
}

%% file: sections/abstract.tex
Maintaining dynamically feasible high-speed flight with reliable obstacle avoidance remains challenging for vision-based quadrotor navigation under limited onboard sensing.
We present DANCER, a single-stage differentiable reinforcement learning framework for agile flight in clutter.
A multimodal context estimator jointly estimates velocity and infers latent context from state and depth-image histories, helping the actor mitigate local trapping under partial observability.
To improve dynamic feasibility, a flatness-based regularizer incorporates thrust and body rate limits into point-mass policy training and applies adaptive soft penalties to their violations.
A field-of-view-inspired look-ahead loss encourages earlier lateral maneuvers, enabling more efficient high-speed avoidance.
Ablation studies demonstrate the contributions of temporal context, feasibility regularization, and the avoidance loss.
In simulation, DANCER achieves competitive success rates and flight speeds compared with four state-of-the-art methods in challenging, unseen cluttered environments.
Real-world experiments demonstrate zero-shot sim-to-real transfer and agile navigation through clutter, with recovery from local trapping and peak speeds up to $9.4\,\mathrm{m/s}$.
A video of the experiments is available at \href{\demovideourl}{\demovideourl}.

%% file: sections/introduction.tex
\section{Introduction}

Micro aerial vehicles (MAVs) enable agile operation in challenging environments for diverse missions, including inspection, exploration, and search and rescue \cite{zhou2022swarm,liu2025slope}.
Recent advances in onboard sensing, computation, and control have enabled high-speed autonomous navigation through unknown, cluttered environments \cite{ren2025safety,zhang2025newton,guan2026loong}.
As flight speed and environmental complexity increase, learning a vision-based navigation policy requires balancing dynamic feasibility with reliable obstacle avoidance.
However, partial observability and nonconvex obstacle geometry make this balance difficult, as locally sensible actions can lead to persistent trapping or overly conservative flight.

Traditional autonomous navigation systems organize perception, planning, and control into modular pipelines \cite{zhou2022swarm,ren2025safety}.
Although effective, these pipelines incur high system complexity and computational overhead, while errors and latency can accumulate across modules.
In contrast, end-to-end visual policies learn direct mappings using privileged imitation learning \cite{loquercio2021learning}, model-free reinforcement learning \cite{yu2025mavrl}, or optimization of differentiable trajectory costs \cite{lu2025yopov2}.
To improve training efficiency, differentiable simulation propagates task gradients through system dynamics \cite{zhang2025newton,li2026simple}.
The choice of training dynamics nevertheless entails a trade-off: lightweight point-mass models \cite{zhang2025newton} support efficient training but may yield high-speed references beyond the low-level controller's tracking capabilities, whereas learning direct low-level control \cite{li2026simple} requires richer dynamics and can make policy optimization more challenging.

High-speed flight therefore motivates explicit treatment of dynamical constraints.
One approach uses differential flatness to express quadrotor states and control inputs in terms of position, yaw, and their derivatives, enabling trajectory optimization to incorporate the corresponding limits \cite{faessler2017differential,wang2022geometrically}.
Another approach is to incorporate full vehicle dynamics and actuator bounds directly, as in time-optimal planning and control \cite{foehn2021time,guan2026loong}.
For learned policies, generic smoothness and control-effort penalties alone do not ensure constraint satisfaction.
To improve constraint satisfaction, existing methods use optimization-embedded trajectory generation \cite{han2025dynamically}, adaptive weighting of constraint penalties \cite{kicki2024constraint}, or runtime safety filtering for collision avoidance \cite{zhang2026shielded}.
For high-speed visual navigation, the challenge is to incorporate thrust and body rate limits into point-mass policy training without introducing online trajectory optimization.

Efficient navigation through dense clutter is further complicated by partial observability.
Limited sensing range and field of view (FoV) can conceal traversable passages and leave local navigation prone to deadlock near large or concave obstacles.
To compensate for incomplete observations, existing methods estimate context from observation histories \cite{nahrendra2025dreamwaqpp,chen2025gradnav} or learn visual memory through recurrent depth reconstruction \cite{yu2025mavrl}.
To mitigate local trapping, other approaches use privileged map information during training to guide detours \cite{lee2025privileged} or predict dead ends to prune trajectories leading into them \cite{zhang2026dpnet}.
Perception-aware approaches further coordinate sensing and motion, guiding exploration of unknown regions \cite{zhai2026pamppi} and accounting for visibility and occlusion \cite{gao2024adaptive}.
Even without deadlock, local collision gradients can favor braking over timely lateral avoidance.
To balance safety and agility, existing methods adapt flight speed to environmental complexity \cite{zhao2024speed} or reshape gradient fields to favor lateral avoidance over braking \cite{li2026simple}.

Despite these advances, learning visual policies that sustain dynamically feasible high-speed flight with reliable obstacle avoidance remains challenging under limited onboard sensing.
To address this challenge, we propose DANCER (\textbf{D}ifferentiable \textbf{A}gile \textbf{N}avigation with \textbf{C}ontext \textbf{E}stimation and Feasibility \textbf{R}egularization), a single-stage differentiable reinforcement learning framework.
Our main contributions are as follows:
\begin{itemize}
    \item A differentiable reinforcement learning framework for agile vision-based quadrotor navigation in cluttered environments, comprising a multimodal context estimator and an actor trained in a single stage.
    The estimator jointly estimates velocity and infers latent context from histories of states and depth images.
    \item A flatness-based regularizer that incorporates thrust and body rate (CTBR) limits into point-mass policy training through adaptive soft penalties, improving dynamic feasibility while preserving flight agility.
    \item An obstacle-avoidance loss for reinforcement learning that penalizes obstacle intrusion into a FoV-inspired look-ahead region along the reference direction, encouraging earlier lateral avoidance and reducing conservative braking during high-speed flight.
    \item Extensive simulation benchmarks against four state-of-the-art methods show higher success rates in unseen cluttered environments, while ablations quantify component contributions. Real-world experiments demonstrate zero-shot sim-to-real transfer, recovery from local trapping, and agile flight through clutter at up to $9.4\,\mathrm{m/s}$.
\end{itemize}

%% file: sections/method.tex
\section{Method}

\begin{figure*}[t]
    \centering
    \includegraphics[width=0.99\textwidth]{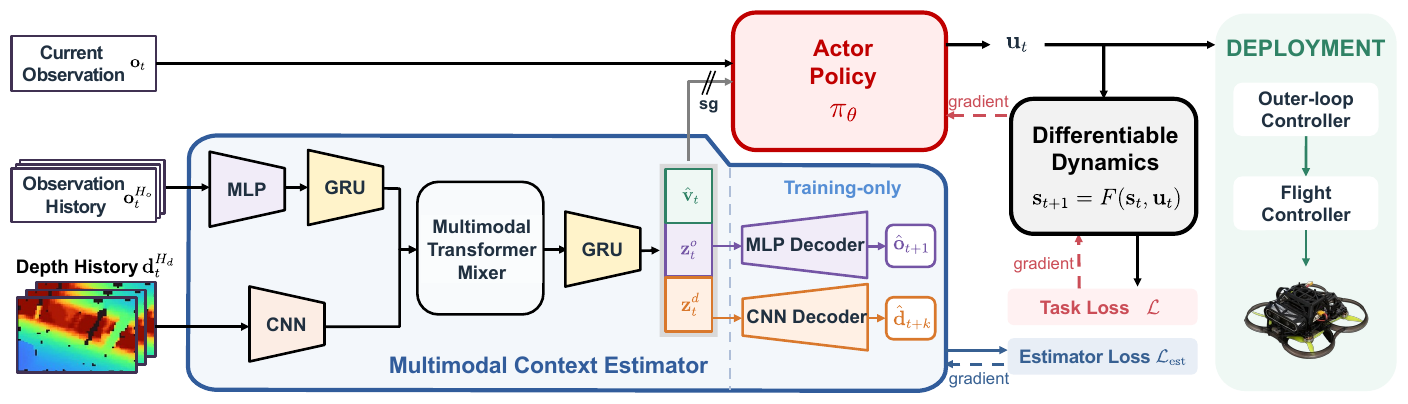}
    \caption{Overview of the proposed differentiable reinforcement learning framework. The estimator encodes state and depth histories into a velocity estimate and latent context, which condition the actor with the current state observation. Training-only decoders supervise reconstruction. The estimator and actor are trained in one stage on shared rollouts, using separate objectives and optimizers. Stop-gradient (sg) blocks actor-loss gradients from updating the estimator. At deployment, the policy action $\mathbf u_t$ serves as the reference for an outer-loop controller, which generates thrust and body rate (CTBR) commands for the onboard flight controller.}
    \label{fig:method_overview}
\end{figure*}

The objective is to learn a vision-based navigation policy that enables high-speed quadrotor flight through cluttered environments to a specified goal while balancing dynamic feasibility with reliable obstacle avoidance.
Three challenges arise in this setting: avoiding local trapping under partial observability without explicit environment mapping, making timely avoidance maneuvers at high speed without excessive braking, and keeping thrust and body rate demands within the vehicle's limits during rapid maneuvers.
As shown in Fig.~\ref{fig:method_overview}, DANCER addresses these challenges through multimodal temporal context estimation, a look-ahead obstacle-avoidance loss, and flatness-based feasibility regularization.

\subsection{Differentiable Reinforcement Learning}

We model navigation as a finite-horizon partially observable Markov decision process (POMDP), defined by the tuple
$\mathcal M=(\mathcal S,\mathcal O,\mathcal A,p,r,\gamma)$.
Here, $\mathbf s_t\in\mathcal S$, $(\mathbf o_t,\mathbf d_t)\in\mathcal O$, and $\mathbf u_t\in\mathcal A$ are the state, multimodal observation, and action, respectively, while $r$ and $\gamma$ denote the reward and discount factor.
The state transition $p$ is induced by the differentiable simulator dynamics $\mathbf s_{t+1}=F(\mathbf s_t,\mathbf u_t)$.
The observation comprises the depth image $\mathbf d_t$ and the state observation
$\mathbf o_t=[\mathbf v_t^{\mathrm{ref}},\mathbf o_t^{\mathrm{att}},\mathbf v_t]^\top$, which contains desired velocity, attitude, and local velocity.
The current desired velocity $\mathbf v_t^{\mathrm{ref}}$ is derived from the displacement to the goal, with its magnitude capped at the reference speed $v_{\mathrm{ref}}$.
The action $\mathbf u_t=[\mathbf a_t^\top,\dot\psi_t]^\top$ comprises acceleration and yaw rate.

We exploit the simulator's differentiable dynamics to compute how policy actions affect future losses \cite{li2026simple}.
For trajectories $\tau=(\mathbf s_0,\mathbf u_0,\ldots,\mathbf s_{T-1},\mathbf u_{T-1},\mathbf s_T)$ generated by the policy $\pi_\theta$ with parameters $\theta$ over a horizon of $T$ steps, the actor minimizes the following objective:
\begin{equation}
    J(\theta)=\mathbb E_{\tau\sim\pi_\theta}
    \!\left[\sum_{t=0}^{T-1}\gamma^t
    \mathcal L(\mathbf s_t,\mathbf u_t)\right],
    \label{eq:rl_objective}
\end{equation}
where $\mathcal L=-r$ denotes the loss.

For efficient long-horizon rollouts, we adopt the differentiable point-mass model \cite{zhang2025newton}, augmented with a yaw update:
\begin{equation}
\begin{aligned}
    \mathbf v_{t+1}&=\mathbf v_t+
    \frac{\mathbf a_t+\mathbf a_{t+1}}{2}\Delta t,\\[-0.2ex]
    \mathbf p_{t+1}&=\mathbf p_t+\mathbf v_t\Delta t
    +\frac{1}{2}\mathbf a_t\Delta t^2,\\[-0.2ex]
    \psi_{t+1}&=\psi_t+\dot\psi_t\Delta t.
\end{aligned}
    \label{eq:rollout_dynamics}
\end{equation}
where $\mathbf p_t$, $\mathbf v_t$, and $\psi_t$ denote position, velocity, and yaw angle, respectively, and $\Delta t$ is the rollout interval.
The yaw rate is propagated kinematically to update the camera heading for subsequent observations and depth rendering.

The actor gradient combines the loss's direct dependence on an action with its dependence on states reached through earlier actions \cite{li2026simple}:
\begingroup
\small
\begin{equation}
\begin{aligned}
    \nabla_\theta J
    ={}&\mathbb E_{\tau\sim\pi_\theta}\!\Bigg[
      \sum_{t=0}^{T-1}\gamma^t\Bigg(
      \frac{\partial\mathcal L(\mathbf s_t,\mathbf u_t)}
      {\partial\mathbf u_t}
      \frac{\partial\mathbf u_t}{\partial\theta}
      \\[-0.2ex]
      &\quad+
      \frac{\partial\mathcal L(\mathbf s_t,\mathbf u_t)}
      {\partial\mathbf s_t}\!
      \sum_{i=1}^{t}\!\left[
      \left(\prod_{j=i+1}^{t}
      \frac{\partial\mathbf s_j}{\partial\mathbf s_{j-1}}\right)\!
      \frac{\partial\mathbf s_i}{\partial\mathbf u_{i-1}}\!
      \frac{\partial\mathbf u_{i-1}}{\partial\theta}
      \right]\!\Bigg)\Bigg].
\end{aligned}
    \label{eq:bptt_gradient}
\end{equation}
\endgroup

Backpropagation through time (BPTT) differentiates the cumulative loss through the dynamics and policy network, yielding the gradient for updating the actor.

\subsection{Multimodal Context Estimator}

Current observations may omit previously seen obstacles, making local trapping harder to avoid.
We therefore use a multimodal context estimator \cite{nahrendra2025dreamwaqpp} to aggregate state and depth histories into compact inputs for an actor multilayer perceptron (MLP), as shown in Fig.~\ref{fig:method_overview}.
Both networks are trained in a single stage.
The estimator processes histories of state observations and depth images,
$\mathbf o_t^{H_o}=(\mathbf o_t,\ldots,\mathbf o_{t-H_o+1})$
and
$\mathbf d_t^{H_d}=(\mathbf d_t,\ldots,\mathbf d_{t-H_d+1})$,
where $H_o$ and $H_d$ are the respective history lengths.
Their paired multimodal observation is denoted by
$\mathbf o_t^{od}=(\mathbf o_t^{H_o},\mathbf d_t^{H_d})$.
The estimator jointly estimates velocity and infers latent context from these histories.
Together with the current state observation, these features are passed to the actor, which outputs the control action
$\mathbf u_t=\pi_\theta(\mathbf o_t,\hat{\mathbf v}_t,\mathbf z_t^o,\mathbf z_t^d)$.

The estimator uses separate state and depth encoders.
An MLP followed by a gated recurrent unit (GRU) encodes the state history, while a convolutional neural network (CNN) encodes the depth history.
A multimodal transformer then fuses the encoded streams, after which a second GRU aggregates the fused representation over time to produce the velocity estimate $\hat{\mathbf v}_t$ and latent context vectors $\mathbf z_t^o$ and $\mathbf z_t^d$.

We train the multimodal context estimator with the loss $\mathcal L_{\mathrm{est}}=\mathcal L_{\mathrm{vel}}+\mathcal L_{\mathrm{VAE}}^o+\mathcal L_{\mathrm{VAE}}^d$, comprising velocity estimation, next-state reconstruction, and temporal depth reconstruction.

To encourage the context estimator to encode explicit motion information \cite{nahrendra2025dreamwaqpp}, the velocity estimate is supervised by the ground-truth velocity $\mathbf v_t$ using mean-squared error (MSE):
\begin{equation}
    \mathcal L_{\mathrm{vel}}=
    \operatorname{MSE}(\hat{\mathbf v}_t,\mathbf v_t),
    \label{eq:velocity_loss}
\end{equation}

For next-state prediction, the state-observation variational autoencoder (VAE) loss combines reconstruction and latent regularization:
\begin{equation}
    \mathcal L_{\mathrm{VAE}}^{o}=
    \operatorname{MSE}(\hat{\mathbf o}_{t+1},\mathbf o_{t+1})
    +\beta D_{\mathrm{KL}}\!\left(
    q(\mathbf z_t^o\mid\mathbf o_t^{od})
    \,\middle\|\,p(\mathbf z_t^o)\right).
    \label{eq:state_vae_loss}
\end{equation}
The MSE reconstruction term encourages the latent context to retain information needed to predict $\mathbf o_{t+1}$.
The Kullback--Leibler (KL) term regularizes the approximate posterior $q(\mathbf z_t^o\mid\mathbf o_t^{od})$ toward the standard-normal prior $p(\mathbf z_t^o)$, with weight $\beta$.

To retain observed geometry and predict future depth observations, the depth VAE combines temporal reconstruction with latent regularization:
\begin{equation}
    \mathcal L_{\mathrm{VAE}}^{d}=
    \sum_{k\in\mathcal K}w_k
    \mathcal L_{\mathrm{rec},k}^d
    +\beta D_{\mathrm{KL}}\!\left(
    q(\mathbf z_t^d\mid\mathbf o_t^{od})
    \,\middle\|\,p(\mathbf z_t^d)\right).
    \label{eq:depth_vae_loss}
\end{equation}
The posterior and prior for $\mathbf z_t^d$ are defined analogously.
The set $\mathcal K=\{-10,0,+5\}$ indexes the temporal depth targets, while $w_k$ weights the corresponding reconstruction losses.

For each offset $k$, the depth reconstruction term is
\begin{equation}
    \mathcal L_{\mathrm{rec},k}^d=
    \!\!\sum_{\!d_{t+k,ij}\neq 0\!}\!
    \left[d_{t+k,ij}^{\,3}(w_r-1)+1\right]\!
    \left(\hat d_{t+k,ij}\!-\!d_{t+k,ij}\right)^2.
    \label{eq:depth_reconstruction}
\end{equation}
Here, $d_{t+k,ij}$ and $\hat d_{t+k,ij}$ are the target and reconstructed normalized depths at valid pixels.
$w_r$ biases the VAE toward more accurate reconstruction of nearby obstacles \cite{jacquet2025neural}.
\subsection{Navigation Objective with Look-Ahead Avoidance}
\label{sec:navigation_objective}

The actor objective combines standard navigation losses with the proposed look-ahead obstacle avoidance and dynamic-feasibility terms.
At each rollout step, it is defined as
\begin{equation}
    \mathcal L =
    \lambda_v\mathcal L_v
    + \lambda_h\mathcal L_h
    + \lambda_s\mathcal L_s
    + \lambda_c\mathcal L_c
    + \lambda_{\mathrm{oa}}\mathcal L_{\mathrm{oa}}
    + \lambda_{\mathrm{dyn}}\mathcal L_{\mathrm{dyn}},
    \label{eq:total_loss}
\end{equation}
where each $\lambda$ denotes the corresponding loss weight.

\subsubsection{Standard Task Losses}

The velocity-tracking loss is
\begin{equation}
    \mathcal L_v =
    \operatorname{SmoothL1}\!\left(\|\mathbf v_t-\mathbf v_t^{\mathrm{ref}}\|_2\right),
    \label{eq:policy_velocity_loss}
\end{equation}
where $\operatorname{SmoothL1}$ is a unit-threshold Huber penalty.

The heading-alignment loss encourages the camera heading to align with the velocity direction:
\begin{equation}
    \mathcal L_h =
    \operatorname{SmoothL1}\!\left(\Delta\psi_t\right),
    \label{eq:heading_loss}
\end{equation}
where $\Delta\psi_t$ is the angle difference between the vehicle's forward axis and velocity direction in the horizontal plane.

To promote dynamical feasibility and suppress command oscillations, we use the following smoothness loss:
\begin{equation}
    \mathcal L_s =
    \lambda_u\|\mathbf u_t\|_2^2+
    \lambda_j\|\dot{\mathbf u}_t\|_2^2.
    \label{eq:smoothness_loss}
\end{equation}

The collision-avoidance loss increases as the MAV approaches obstacles, encouraging the policy to maintain a safe clearance \cite{zhang2025newton}:
\begin{equation}
    \mathcal L_c =
    v_t^c\!\left(
    \max(c_{\mathrm{safe}}-\delta_t,0)^2+
    \beta_1\ln(1+e^{-\beta_2\delta_t})
    \right),
    \label{eq:collision_loss}
\end{equation}
where $\delta_t$ is the local obstacle clearance queried from simulator geometry during training, and $v_t^c$ is an approach-speed weight.
The quadratic term penalizes clearance below $c_{\mathrm{safe}}$, while the softplus term provides a smooth collision penalty parameterized by $\beta_1$ and $\beta_2$.

\begin{figure}[!t]
    \centering
    \setlength{\abovecaptionskip}{1pt}
    \includegraphics[width=\columnwidth,trim=0 32bp 0 0,clip]{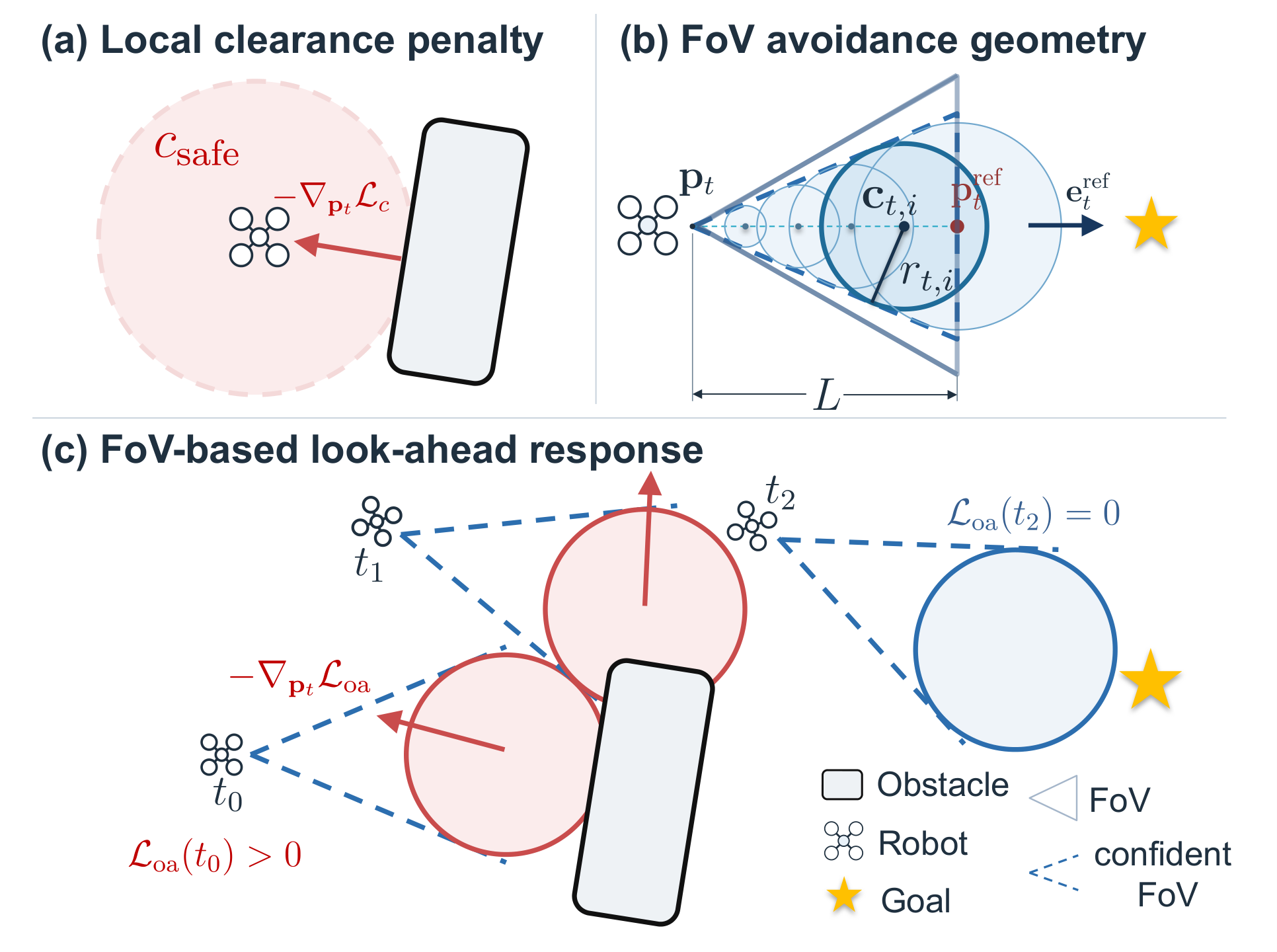}
    \caption{Schematic of FoV-inspired look-ahead obstacle avoidance. (a) The local clearance penalty can favor braking in a head-on approach. (b) Ball approximation of the confident FoV along the reference direction. (c) Obstacle intrusion activates the look-ahead loss before vehicle contact. Only the terminal ball, which overlaps the obstacle first in this example, is shown for clarity, while all $M$ balls are evaluated. Red balls indicate intrusion, and red arrows show negative position gradients.}
    \label{fig:fov_lookahead}
\end{figure}

\subsubsection{FoV-Inspired Look-Ahead Obstacle Avoidance Loss}

The local collision penalty $\mathcal L_c$ may favor deceleration over early lateral avoidance during high-speed flight \cite{li2026simple}.
In a head-on approach, its local optimization direction, given by $-\nabla_{\mathbf p_t}\mathcal L_c$, points mainly backward (Fig.~\ref{fig:fov_lookahead}(a)).
Inspired by the confident field-of-view (FoV) geometry developed for occlusion-effect avoidance in target tracking \cite{gao2024adaptive}, we introduce a look-ahead obstacle-avoidance loss to promote earlier avoidance.

We place a local reference point $\mathbf p_t^{\mathrm{ref}}=\mathbf p_t+L\mathbf e_t^{\mathrm{ref}}$ at a fixed distance $L$ along the goal-directed unit vector $\mathbf e_t^{\mathrm{ref}}$.
To evaluate intrusion ahead, we use $M$ balls with equally spaced centers along this segment and radii increasing linearly with distance from the vehicle (Fig.~\ref{fig:fov_lookahead}(b)):
\begin{equation}
    \mathbf c_{t,i}=\mathbf p_t+\mu_iL\mathbf e_t^{\mathrm{ref}},
    \qquad
    r_{t,i}=\rho_c\mu_iL,
    \qquad \mu_i=i/M,
    \label{eq:fov_geometry}
\end{equation}
Here, $\mathbf c_{t,i}$ and $r_{t,i}$ are the center and radius of ball $i=1,\ldots,M$, $\mu_i$ is its fractional position along the segment, and $\rho_c$ controls the region width.

$\mathcal D_{t,i}$ is the distance from $\mathbf c_{t,i}$ to the nearest obstacle, queried from simulator geometry.
The intrusion loss is
\begin{equation}
    \mathcal L_{\mathrm{oa}} =
    \sum_{i=1}^{M}
    \operatorname{SmoothL1}\!\left(\max(r_{t,i}-\mathcal D_{t,i},0)\right)
    .
    \label{eq:fov_loss}
\end{equation}

Penalties activate when $r_{t,i}>\mathcal D_{t,i}$ and are summed over all $M$ balls.
The gradient $-\nabla_{\mathbf p_t}\mathcal L_{\mathrm{oa}}$ points toward lower intrusion loss.
Backpropagating this loss through the rollout trains the actor, encouraging earlier avoidance (Fig.~\ref{fig:fov_lookahead}(c)).

\raggedbottom

\subsection{Adaptive Flatness-Based Feasibility Regularization}
\label{sec:feasibility_regularization}

Promoting dynamic feasibility through the control-effort penalty can be conservative.
To improve flight agility, we instead adaptively penalize violations of flatness-derived thrust and body rate (CTBR) limits during training.

\subsubsection{Flatness-Based CTBR Mapping}

Using differential flatness and the Hopf parameterization \cite{faessler2017differential,watterson2020hopf}, we obtain thrust $f_t$ and the body rate quantities $\|\boldsymbol\omega_{xy,t}\|_2$ and $\omega_{z,t}$:
\begin{equation}
    f_t=\|\mathbf a_t-\mathbf g\|_2,
    \qquad
    \mathbf b_{3,t}=\frac{\mathbf a_t-\mathbf g}{f_t}.
    \label{eq:ctbr_thrust_mapping}
\end{equation}
\begin{equation}
\begin{aligned}
    \|\boldsymbol\omega_{xy,t}\|_2
    &=\frac{\|\mathbf b_{3,t}\times\mathbf j_t\|_2}{f_t},\\
    \omega_{z,t}
    &=\frac{b_{y,t}j_{x,t}-b_{x,t}j_{y,t}}
    {f_t(1+b_{z,t})}+\dot\psi_t.
\end{aligned}
    \label{eq:ctbr_rate_mapping}
\end{equation}
Here, $\mathbf b_{3,t}=[b_{x,t},b_{y,t},b_{z,t}]^\top$ is the body $z$-axis, $\mathbf g$ is gravity, and $\mathbf j_t=\dot{\mathbf a}_t=[j_{x,t},j_{y,t},j_{z,t}]^\top$ is jerk.

\subsubsection{Adaptive Constraint Weighting}

To constrain the quadrotor's thrust and body rates within prescribed limits, we define the inequality constraints as
\begin{equation}
    \boldsymbol\epsilon_t =
    \begin{bmatrix}
        (f_t-f_c)^2-f_r^2\\
        \|\boldsymbol\omega_{xy,t}\|_2^2-\omega_{xy,\max}^2\\
        \omega_{z,t}^2-\omega_{z,\max}^2
    \end{bmatrix}
    \preceq \mathbf 0,
    \label{eq:ctbr_residuals}
\end{equation}
where $f_c=(f_{\max}+f_{\min})/2$ and $f_r=(f_{\max}-f_{\min})/2$ are the center and radius of the thrust interval, respectively.

These inequalities are incorporated into training through soft penalties on their violations:
\begin{equation}
\begin{aligned}
    \ell_{t,i}
    &=\operatorname{SmoothL1}\!\left(\max(\epsilon_{t,i},0)\right),\\
    \mathcal L_{\mathrm{dyn}}
    &=\sum_{i=1}^{3}e^{\alpha_i}\ell_{t,i},
\end{aligned}
    \label{eq:ctbr_loss}
\end{equation}
where $e^{\alpha_i}>0$ is the corresponding penalty weight.

Since the three constraint losses differ in scale and optimization difficulty, fixed weights can lead to inefficient and imbalanced optimization.
Following the constraint-metric learning strategy of \cite{kicki2024constraint}, we assign each constraint a prescribed loss budget $\bar C_i$ and update its metric parameter $\alpha_i$ according to the loss-to-budget ratio:
\begin{figure*}[!t]
    \centering
    \setlength{\abovecaptionskip}{0pt}
    \includegraphics[width=0.99\textwidth,trim=0 1bp 0 0,clip]{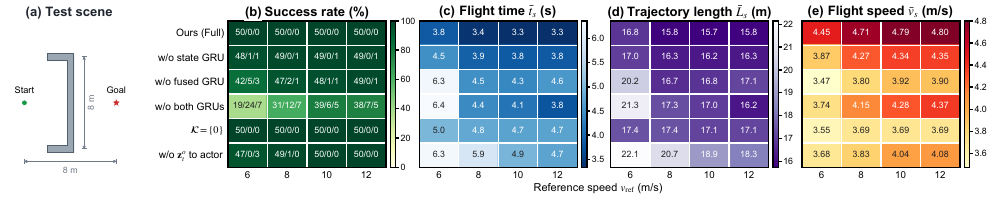}
    \caption{Temporal-context ablations at $v_{\mathrm{ref}}\in\{6,8,10,12\}\,\mathrm{m/s}$. (a) U-wall test scene, with the opening facing the start and both the start--goal distance and wall width equal to $8\,\mathrm{m}$. (b) Success rate with annotated S/T/C counts. (c)--(e) Average flight time $\bar t_s$, trajectory length $\bar L_s$, and flight speed $\bar v_s$ over successful flights, respectively. Darker colors indicate better performance in (b)--(e).}
    \label{fig:temporal-context-ablation}
\end{figure*}

\begin{figure*}[!t]
    \centering
    \setlength{\abovecaptionskip}{0pt}
    \includegraphics[width=0.98\textwidth]{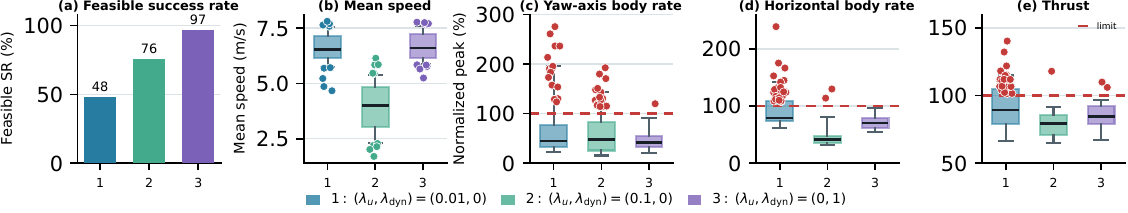}
    \caption{Dynamic-feasibility regularization ablation over 100 randomized test scenes. (a) Feas. SR, which requires goal arrival without any constraint violation, (b) mean speed over successful trials, and (c)--(e) normalized peak values for each constraint. Boxes span the 25th--75th percentiles and whiskers the 5th--95th percentiles. Dashed lines mark the dynamical limits. Red markers indicate trials with limit violations.}
    \label{fig:ctbr-feasibility-distribution}
    \vspace{-3pt}
\end{figure*}

\begin{equation}
    \Delta\alpha_i
    =\eta\log\frac{\ell_i}{\bar C_i},
    \qquad
    \alpha_i\leftarrow\alpha_i+\Delta\alpha_i.
    \label{eq:weight_update}
\end{equation}
where $\ell_i=\sum_{t=0}^{T-1}\ell_{t,i}$ is the rollout loss for constraint $i$ and $\eta>0$ is the metric-learning rate.
Thus, $e^{\alpha_i}$ increases when $\ell_i>\bar C_i$ and relaxes otherwise, facilitating balanced optimization across the constraints.
At each training iteration, the policy parameters and metric weights are updated in turn.
When training with $\mathcal L_{\mathrm{dyn}}$, we set $\lambda_u=0$ to remove the control-effort penalty.
The feasibility regularizer instead penalizes only dynamical-constraint violations, allowing more agile flight.

\flushbottom

%% file: sections/experiments.tex
\section{Experiments}

\subsection{Experimental Setup}
\label{sec:experimental-setup}

We evaluate DANCER through ablation studies, benchmarks, and real-world flight experiments.
The policy is trained for 50,000 iterations in 64 parallel environments using a differentiable simulation framework based on \cite{zhang2025newton}, with training scenes randomly generated from obstacle primitives including spheres, boxes, and vertical or horizontal cylinders.
To facilitate sim-to-real transfer, we apply domain randomization and inject stereo-depth noise during training.
All simulation experiments are run on a workstation with an AMD Ryzen 9 9950X3D CPU and an NVIDIA GeForce RTX 5090 GPU.
At deployment, a $100\,\mathrm{Hz}$ outer-loop controller maps the policy's $15\,\mathrm{Hz}$ acceleration and yaw-rate references to CTBR commands, combining attitude-error feedback with yaw-rate feedforward.

\subsection{Ablation Studies}
\label{sec:ablation-studies}

To assess the contribution of each component, we separately ablate temporal context, dynamic-feasibility regularization, and the FoV avoidance loss.

\subsubsection{Temporal Context}
\label{sec:temporal-context-ablation}

We compare Ours (Full) with five variants that bypass the state GRU, the fused GRU, or both GRUs, restrict depth reconstruction to $\mathcal K=\{0\}$, or withhold $\mathbf z_t^o$ from the actor. We evaluate each configuration in 50 trials at each reference speed $v_{\mathrm{ref}}\in\{6,8,10,12\}\,\mathrm{m/s}$. The start and goal are $8\,\mathrm{m}$ apart, with an $8\,\mathrm{m}$-wide U-wall between them whose opening faces the start and can induce local deadlock.

Fig.~\ref{fig:temporal-context-ablation} reports success rates and flight performance. We classify the event as collision-free arrival (S), collision (C), or timeout (T) if neither event occurs within $20\,\mathrm{s}$. Full reaches the goal collision-free within the time limit in all 200 trials. At every reference speed, it attains the lowest mean flight time $\bar t_s$, shortest mean trajectory length $\bar L_s$, and highest mean flight speed $\bar v_s$, indicating faster arrival, less circuitous motion, and more sustained progress, respectively. Removing both GRUs causes the largest degradation, yielding aggregate S/T/C counts of $127/49/24$, with timeouts dominating the failures. The single-GRU and $\mathbf z_t^o$ ablations produce smaller reductions in success rate, while restricting reconstruction to $\mathcal K=\{0\}$ retains $200/0/0$ but increases flight time and trajectory length at every speed. At lower reference speeds, the ablated variants generally show reduced success, which may reflect greater susceptibility to local trapping when slower traversal requires out-of-view obstacle geometry to be retained for longer. These results indicate that the temporal-context components collectively mitigate local trapping and improve navigation efficiency in the partially observable, deadlock-prone environment.

\subsubsection{Dynamic-Feasibility Regularization}

We evaluate the three policies in the same 100 randomized scenes composed of the training obstacle primitives, with varying obstacle densities. Configurations 1 and 2 use the point-mass control-effort penalty in \eqref{eq:smoothness_loss} with $\lambda_u=0.01$ and $0.1$, respectively, whereas Configuration 3 (Ours) activates the proposed regularizer with $(\lambda_u,\lambda_{\mathrm{dyn}})=(0,1)$. All configurations share the limits $f_t\in[7,20]\,\mathrm{m/s^2}$, $\|\boldsymbol\omega_{xy,t}\|_2\leq3\,\mathrm{rad/s}$, and $|\omega_{z,t}|\leq2\,\mathrm{rad/s}$.

Fig.~\ref{fig:ctbr-feasibility-distribution}(a) reports feasible success rate (Feas. SR), which requires goal arrival without any constraint violation, while Fig.~\ref{fig:ctbr-feasibility-distribution}(b) reports mean speed over successful trials. Configuration 1 reaches every goal but yields only $48\%$ Feas. SR, revealing frequent constraint violations under the weaker point-mass penalty. Strengthening this penalty in Configuration 2 raises Feas. SR to $76\%$ but reduces mean speed to $3.94\,\mathrm{m/s}$. In contrast, the proposed regularizer yields the fewest such violations, achieving $97\%$ Feas. SR while maintaining a higher mean speed of $6.67\,\mathrm{m/s}$. These results indicate a better feasibility--agility trade-off.

Fig.~\ref{fig:ctbr-feasibility-distribution}(c)--(e) further compare the per-flight peaks of $|\omega_{z,t}|$, $\|\boldsymbol\omega_{xy,t}\|_2$, and $|f_t-f_c|$, each normalized by its corresponding limit. At the 95th percentile, the peaks for Configuration 1 reach $196\%$, $142\%$, and $115\%$, exceeding all three limits. Configuration 2 lowers them to $144\%$, $80\%$, and $92\%$, with only $|\omega_{z,t}|$ remaining above its limit. In contrast, Configuration 3 keeps all three 95th-percentile values below their limits, at $91\%$, $96\%$, and $97\%$, while only a few moderate exceedances remain, indicating more consistent constraint satisfaction.

\subsubsection{FoV-Inspired Look-Ahead Avoidance}
\label{sec:fov-avoidance-ablation}

\input{tables/fov_avoidance_ablation.tex}

\begin{figure}[!t]
    \centering
    \setlength{\abovecaptionskip}{0pt}
    \includegraphics[width=\columnwidth,trim=0 6pt 0 0,clip]{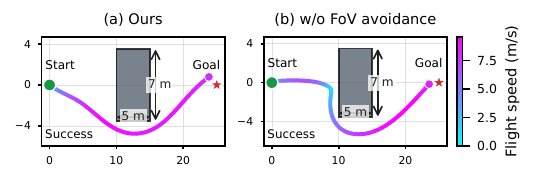}
    \caption{Representative trajectories with and without the FoV avoidance loss. The full policy begins the lateral bypass earlier and avoids the pronounced slowdown observed in the ablated policy.}
    \label{fig:fov-avoidance-ablation}
    \vspace{-3pt}
\end{figure}

To isolate the FoV avoidance loss, the \emph{w/o FoV avoidance} policy removes only $\mathcal L_{\mathrm{oa}}$ from our policy (Ours). We evaluate each policy in 10 trials around a large obstacle at $v_{\mathrm{ref}}=8\,\mathrm{m/s}$.
As shown in Table~\ref{tab:fov-avoidance-ablation}, although both policies reach the goal in all 10 trials, Ours reduces $\bar t_s$ from $5.88$ to $4.02\,\mathrm{s}$ and increases $\bar v_s$ from $4.93$ to $6.65\,\mathrm{m/s}$. Fig.~\ref{fig:fov-avoidance-ablation} shows that the FoV avoidance loss prompts an earlier lateral bypass without the pronounced slowdown observed in the ablated policy, yielding a shorter path and faster traversal. These results demonstrate more efficient high-speed avoidance of the large obstacle.

\subsection{Navigation Benchmark}
\label{sec:benchmark-comparisons}

\input{tables/navigation_benchmark}

\begin{figure*}[!t]
    \centering
    \setlength{\abovecaptionskip}{1pt}
    \makebox[\textwidth][c]{%
        \includegraphics[width=1.10\textwidth]{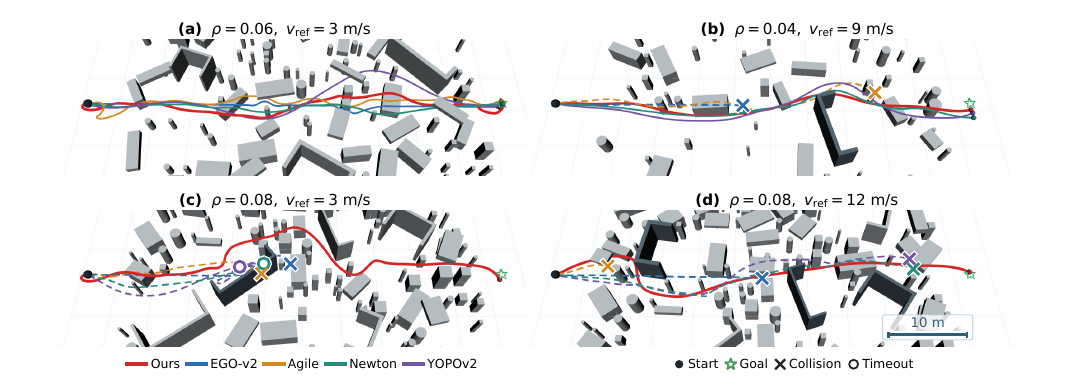}%
    }
    \caption{Representative trajectories in unseen cluttered environments. All methods succeed at low speed in (a), while only a subset succeeds at high speed in sparse clutter in (b). Ours is the only method to succeed in the dense deadlock-prone case in (c) and the dense high-speed case in (d). Solid and dashed trajectories denote success and failure, respectively.}
    \label{fig:benchmark-trajectories}
\end{figure*}

We compare our full method against state-of-the-art vision-based navigation methods, including EGO-v2~\cite{zhou2022swarm}, Agile~\cite{loquercio2021learning}, Newton~\cite{zhang2025newton}, and YOPOv2~\cite{lu2025yopov2}, on a suite of unseen cluttered environments, some of which are shown in Fig.~\ref{fig:benchmark-trajectories}. EGO-v2 is an optimization-based local planner, Agile adopts teacher--student imitation learning, Newton uses differentiable physics for policy learning, and YOPOv2 performs end-to-end planning from perception to action. All methods receive the same rendered scenes and depth observations from VisFly~\cite{li2024visfly}, while each method retains its native dynamics and control stack. Our method uses an outer-loop controller to generate low-level control commands from the policy action. The benchmark spans densities $\rho\in\{0.04,0.06,0.08\}\,\mathrm{obstacles}/\mathrm{m}^{2}$ and reference speeds $v_{\mathrm{ref}}\in\{3,6,9,12\}\,\mathrm{m/s}$. Each density--speed setting contains 25 trials, yielding 300 trials per method. All methods use identical start--goal pairs separated by $54\,\mathrm{m}$. Success is defined as collision-free goal arrival within the time limit.

As shown in Table~\ref{tab:navigation-benchmark}, success rates generally decrease with increasing reference speed and obstacle density. Overall, Ours completes 273 of 300 trials (\textbf{91.0\%}), compared with 186 (\textbf{62.0\%}) for YOPOv2, 140 (\textbf{46.7\%}) for Newton, 56 (\textbf{18.7\%}) for EGO-v2, and 24 (\textbf{8.0\%}) for Agile. Moreover, Ours achieves the highest success count in every density--speed setting without any timeouts, while maintaining competitive flight time and speed, indicating a more favorable safety--aggressiveness trade-off across the evaluated environments. At $v_{\mathrm{ref}}\in\{9,12\}\,\mathrm{m/s}$, Ours records the second-lowest jerk across all densities while sustaining high flight speeds, indicating comparatively smooth motion favorable for controller tracking under dynamical constraints. In the most challenging setting, at $v_{\mathrm{ref}}=12\,\mathrm{m/s}$ and $\rho=0.08$, Ours succeeds in 16/25 trials, compared with 7/25 for Newton and 4/25 for YOPOv2, whereas EGO-v2 and Agile record no success.

EGO-v2 and Agile degrade rapidly as task difficulty increases. For EGO-v2, this trend is consistent with the reduced reaction margin of local replanning at high speed. Although Agile records the shortest flight times on successful trials, it succeeds in only 24 of 300 trials, indicating limited collision-avoidance robustness in dense, high-speed settings. This may reflect its limited generalization beyond the training demonstrations. Newton remains more robust than these two baselines, but its lower flight speeds indicate more conservative behavior, while its 97 timeouts suggest that it is prone to becoming trapped in dead-end regions. YOPOv2 performs well overall but degrades at $12\,\mathrm{m/s}$, suggesting that its trajectories may become difficult to track at high speed without explicit low-level control constraints. Overall, Ours maintains higher success rates at high speed in cluttered environments, including U-shaped walls unseen during training.

Fig.~\ref{fig:benchmark-trajectories} presents representative trajectories in four distinct settings. In the low-speed case in Fig.~\ref{fig:benchmark-trajectories}(a), all five methods reach the goal despite choosing different passages through the same clutter. In the sparse high-speed case in Fig.~\ref{fig:benchmark-trajectories}(b), Ours, Newton, and YOPOv2 reach the goal, whereas EGO-v2 and Agile collide before passing the obstacle cluster. In the dense low-speed case in Fig.~\ref{fig:benchmark-trajectories}(c), a U-wall blocks the direct path. Ours passes around the left side of the wall and reaches the goal. EGO-v2 and Agile collide near the enclosure, while Newton and YOPOv2 time out without clearing the wall. In the dense high-speed case in Fig.~\ref{fig:benchmark-trajectories}(d), only Ours traverses the dense clutter and reaches the goal, whereas all four baselines collide before reaching the goal.

\subsection{Real-World Experiments}
\label{sec:real-world}

DANCER is trained entirely in simulation and deployed zero-shot on a quadrotor. The policy uses forward-facing depth images from an Intel RealSense D435i, with pose and velocity provided by external motion capture. TensorRT inference runs on an onboard NVIDIA Jetson Orin NX (16\,GB) at $15\,\mathrm{Hz}$ with a mean inference time of approximately $2.7\,\mathrm{ms}$.

\begin{figure}[!t]
    \centering
    \setlength{\abovecaptionskip}{1pt}
    \includegraphics[width=\columnwidth]{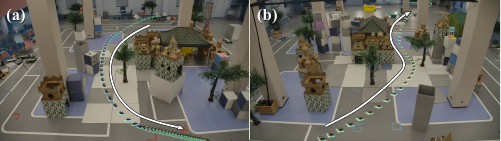}
    \caption{Representative real-world flight composite trajectories: (a) early lateral bypass of large obstacles and (b) traversal through heterogeneous clutter.}
    \label{fig:real-world-results}
\end{figure}

\begin{figure}[!t]
    \centering
    \setlength{\abovecaptionskip}{1pt}
    \includegraphics[width=\columnwidth]{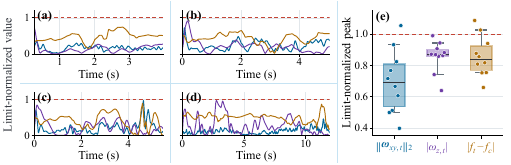}
    \caption{(a)--(d) Limit-normalized values of horizontal body rate, yaw-axis body rate, and thrust deviation for the flights in Fig.~\ref{fig:real-world-results}(a), Fig.~\ref{fig:real-world-results}(b), Fig.~\ref{fig:first-page-overview}(b,d), and Fig.~\ref{fig:first-page-overview}(a,c), respectively. (e) Limit-normalized per-flight peaks from ten real-world experiments with different start--goal pairs and obstacle distributions. Dashed lines mark the corresponding limits.}
    \label{fig:real-world-dynamics}
\end{figure}

The policy adapts its avoidance behavior to different obstacle geometries. In Fig.~\ref{fig:real-world-results}(a), it initiates a lateral bypass ahead of a large obstacle, reflecting the early avoidance behavior examined in the FoV ablation. In (b), it traverses irregular branches and foliage with a peak speed of $8.5\,\mathrm{m/s}$, demonstrating transfer from obstacle primitives used in training to heterogeneous physical clutter.

More striking examples of agility and adaptability are shown in Fig.~\ref{fig:first-page-overview}. Compared with Fig.~\ref{fig:real-world-results}(b), the scene in Fig.~\ref{fig:first-page-overview}(b,d) includes additional low obstacles. The MAV climbs over them before reaching a peak speed of $9.4\,\mathrm{m/s}$ at $t=4.6\,\mathrm{s}$. In Fig.~\ref{fig:first-page-overview}(a,c), the MAV escapes a local dead end through maneuvers that temporarily oppose the goal direction, then promptly accelerates toward the goal once clear of the surrounding obstacles.

Fig.~\ref{fig:real-world-dynamics}(a)--(d) shows the control input profiles of the four representative flights: body rates and thrust deviation, normalized by the dynamical limits used during training. In (a,b), the control inputs retain clear margins below the limits through most of the flight. The rapid climb and descent in (c) bring $\|\boldsymbol{\omega}_{xy,t}\|_2$ and $|f_t-f_c|$ close to their limits. In (d), rapid reorientation to escape the local dead end brings $|\omega_{z,t}|$ close to its limit. Together, these responses show that the policy adjusts its actions to the task demands, enabling diverse agile maneuvers in real-world flight.

To further assess dynamic feasibility, we evaluate ten flights across different obstacle layouts, with start--goal distances of $15.0$--$25.5\,\mathrm{m}$ and reference speeds of $6$--$12\,\mathrm{m/s}$. The experimental flights are shown in \demovideolink. Fig.~\ref{fig:real-world-dynamics}(e) summarizes their per-flight control-input peaks, including those of the four examples above. The upper tails of the peak distributions lie close to the dynamical limits, as observed for the proposed method in simulation (Fig.~\ref{fig:ctbr-feasibility-distribution}). These real-world results further support the effectiveness of the proposed regularization in achieving a balance between dynamical feasibility and agility.

%% file: tables/fov_avoidance_ablation.tex
\begin{table}[!t]
\centering
\setlength{\abovecaptionskip}{3pt}
\caption{Ablation of the FoV avoidance loss in a scene with a large obstacle.}
\label{tab:fov-avoidance-ablation}
\scriptsize
\begin{tabular}{lcccc}
\toprule
Policy & Goal SR & $\bar t_s$ (s) & $\bar L_s$ (m) & $\bar v_s$ (m/s) \\
\midrule
Ours & 10/10 & 4.02 & 27.17 & 6.65 \\
w/o FoV avoidance & 10/10 & 5.88 & 28.86 & 4.93 \\
\bottomrule
\end{tabular}
\vspace{-3pt}
\end{table}

%% file: tables/navigation_benchmark.tex
\begin{table*}[!t]
    \centering
    \caption{Navigation benchmark in unseen cluttered environments.}
    \label{tab:navigation-benchmark}
    \scriptsize
    \setlength{\tabcolsep}{1.35pt}
    \renewcommand{\arraystretch}{1.08}
    \setlength{\aboverulesep}{0.18ex}
    \setlength{\belowrulesep}{0.18ex}
    \newcommand{\best}[1]{\cellcolor{blue!20}\textbf{#1}}
    \newcommand{\second}[1]{\cellcolor{blue!8}#1}
    \newcommand{\methodcell}[1]{\raisebox{-4pt}[0pt][0pt]{\shortstack[c]{#1}}}
    \newcommand{\methodcellthree}[1]{\raisebox{-7pt}[0pt][0pt]{\shortstack[c]{#1}}}
    \newcommand{\methodcellone}[1]{\raisebox{0pt}[0pt][0pt]{\shortstack[c]{#1}}}
    \begin{tabular*}{\dimexpr\textwidth-3pt\relax}{@{\extracolsep{\fill}}cccccc@{\hspace{3pt}}cccc@{\hspace{3pt}}cccc@{\hspace{3pt}}cccc@{}}
        \toprule
        & & \multicolumn{4}{c}{$v_{\mathrm{ref}}=3\,\mathrm{m/s}$}
          & \multicolumn{4}{c}{$v_{\mathrm{ref}}=6\,\mathrm{m/s}$}
          & \multicolumn{4}{c}{$v_{\mathrm{ref}}=9\,\mathrm{m/s}$}
          & \multicolumn{4}{c}{$v_{\mathrm{ref}}=12\,\mathrm{m/s}$} \\
        \cmidrule(lr){3-6}\cmidrule(lr){7-10}\cmidrule(lr){11-14}\cmidrule(lr){15-18}
        Method & $\rho$ & S/T/C & $\bar t_s$ & $\bar v_s$ & $\bar j_s$
          & S/T/C & $\bar t_s$ & $\bar v_s$ & $\bar j_s$
          & S/T/C & $\bar t_s$ & $\bar v_s$ & $\bar j_s$
          & S/T/C & $\bar t_s$ & $\bar v_s$ & $\bar j_s$ \\
        \midrule

          & 0.04 & 12/0/13 & \second{18.95} & 2.92 & \second{5.35} & 9/0/16 & \second{11.31} & 5.10 & 24.14 & 6/1/18 & 9.86 & 6.14 & 34.22 & 4/1/20 & 7.58 & 7.36 & 26.59 \\
        \methodcell{EGO-v2\\\cite{zhou2022swarm}}
          & 0.06 & 11/1/13 & \second{20.11} & 2.84 & 8.92 & 4/0/21 & 13.11 & 4.60 & 35.64 & 0/0/25 & -- & -- & -- & 0/1/24 & -- & -- & -- \\
          & 0.08 & 9/0/16 & \best{20.77} & \second{2.79} & 9.65 & 1/0/24 & \best{13.41} & \second{4.38} & 33.73 & 0/1/24 & -- & -- & -- & 0/0/25 & -- & -- & -- \\
        \midrule
        
          & 0.04 & 6/0/19 & \best{18.45} & \second{3.02} & 14.49 & 6/0/19 & \best{9.97} & \best{5.61} & 33.29 & 3/0/22 & \best{7.39} & \best{7.64} & 75.78 & 2/0/23 & \best{6.26} & \best{8.89} & 82.10 \\
        \methodcell{Agile\\\cite{loquercio2021learning}}
          & 0.06 & 2/0/23 & \best{18.52} & \second{3.02} & 13.88 & 3/0/22 & \best{10.03} & \best{5.59} & 37.25 & 2/0/23 & \best{7.42} & \best{7.61} & 64.73 & 0/0/25 & -- & -- & -- \\
        & 0.08 & 0/0/25 & -- & -- & -- & 0/0/25 & -- & -- & -- & 0/0/25 & -- & -- & -- & 0/0/25 & -- & -- & -- \\
        \midrule
        
          & 0.04 & 16/8/1 & 21.53 & 2.57 & 5.84 & 14/8/3 & 12.23 & 4.84 & \second{6.54} & 13/8/4 & 11.97 & 5.89 & \best{10.10} & \second{12/9/4} & 11.91 & 6.01 & \best{12.97} \\
        \methodcell{Newton\\\cite{zhang2025newton}}
          & 0.06 & 16/5/4 & 25.96 & 2.26 & \second{6.05} & 15/5/5 & 15.86 & 3.79 & \second{6.98} & 12/6/7 & 14.17 & 4.25 & \best{8.94} & \second{9/3/13} & 13.79 & 4.31 & \best{10.03} \\
        & 0.08 & 9/12/4 & 27.07 & 2.17 & \second{6.90} & 10/11/4 & 19.07 & 3.34 & \second{7.22} & 7/11/7 & 15.27 & 4.07 & \best{10.02} & \second{7/11/7} & 18.48 & 3.58 & \best{9.49} \\
        \midrule
        
          & 0.04 & \second{23/1/1} & 27.83 & 2.14 & \best{0.84} & \second{20/4/1} & 13.13 & 4.55 & \best{5.46} & \second{20/2/3} & 9.17 & 6.62 & 20.91 & 11/3/11 & 8.01 & 7.89 & 58.44 \\
        \methodcell{YOPOv2\\\cite{lu2025yopov2}}
          & 0.06 & \second{21/2/2} & 28.96 & 2.17 & \best{0.84} & \second{22/2/1} & 14.20 & 4.34 & \best{6.31} & \second{14/1/10} & 10.04 & 6.23 & 25.18 & 5/2/18 & \second{9.18} & \second{7.09} & 66.48 \\
        & 0.08 & \second{17/6/2} & 33.63 & 1.90 & \best{0.86} & \second{18/4/3} & 17.23 & 3.68 & \best{6.13} & \second{11/3/11} & \best{11.53} & \second{5.65} & 25.92 & 4/5/16 & \best{10.87} & \second{6.03} & 64.14 \\
        \midrule
        
          & 0.04 & \best{25/0/0} & 22.67 & \best{3.04} & 7.79 & \best{25/0/0} & 11.97 & \second{5.37} & 13.05 & \best{25/0/0} & \second{8.87} & \second{7.21} & \second{18.15} & \best{21/0/4} & \second{7.32} & \second{8.48} & \second{23.01} \\
        \methodcellone{\textbf{Ours}}
          & 0.06 & \best{25/0/0} & 22.68 & \best{3.22} & 9.11 & \best{25/0/0} & \second{12.10} & \second{5.25} & 14.74 & \best{24/0/1} & \second{9.75} & \second{6.95} & \second{19.06} & \best{19/0/6} & \best{8.86} & \best{7.71} & \second{22.64} \\
        & 0.08 & \best{25/0/0} & \second{25.83} & \best{3.15} & 9.45 & \best{24/0/1} & \second{16.54} & \best{4.62} & 15.02 & \best{19/0/6} & \second{14.06} & \best{5.81} & \second{19.61} & \best{16/0/9} & \second{11.58} & \best{6.83} & \second{21.78} \\
        \bottomrule
    \end{tabular*}
    \vspace{0.25ex}
    \parbox{0.99\textwidth}{\scriptsize
    \textit{Note:} $\rho$ is obstacle density. S/T/C denotes success, timeout, and collision. Each setting contains 25 trials across five randomized scenes.
    $\bar t_s$, $\bar v_s$, and $\bar j_s$ denote the average flight time (s), velocity magnitude (m/s), and jerk magnitude (m/s$^3$), respectively, over successful trials. -- denotes no successful trial.
    Darker and lighter blue indicate the best and second-best values, respectively.}
\end{table*}

%% file: sections/conclusion.tex
\section{Conclusion}

We presented DANCER, a single-stage differentiable reinforcement learning framework for agile quadrotor navigation under limited onboard sensing.
Simulation benchmarks and ablation studies demonstrate improved dynamical-constraint satisfaction and reduced local trapping while maintaining high-speed flight in clutter.
The learned policy requires neither explicit mapping nor online trajectory optimization, and real-world experiments across different environments demonstrate zero-shot sim-to-real transfer and agile flight through clutter.
In future work, we aim to extend the framework to more diverse environments and explore the integration of vision-language reasoning with agile control to support more complex navigation tasks.